\documentclass[a4paper,fleqn]{cas-dc}

\usepackage[numbers]{natbib}
\usepackage{amsmath,amssymb}
\usepackage{graphicx}
\usepackage{subcaption}
\usepackage{booktabs}
\usepackage{multirow}
\usepackage{hyperref}
\expandafter\def\expandafter\UrlBreaks\expandafter{\UrlBreaks\do\-}
\graphicspath{{../Master/images/}{../Master/Ilustraciones/}}

\begin{document}
\let\WriteBookmarks\relax
\def\floatpagepagefraction{1}
\def\textpagefraction{.001}

\shorttitle{Controllable Synthetic Data for Data-Efficient Object Detection}
\shortauthors{Peña-Seco et~al.}

\title[mode=title]{Controllable Synthetic Data Generation for Data-Efficient Object Detection in Real-World Domains}

\author[1]{Jose R. Peña-Seco}[orcid=0009-0006-8758-4775]
\fnmark[1]
\ead{jose.pena@ulpgc.es}
\credit{Conceptualization, Methodology, Software, Data curation, Investigation, Formal analysis, Validation, Visualization, Writing -- original draft}

\author[2]{Jonay Suárez-Ramírez}[orcid=0000-0002-6914-8308]
\fnmark[1]
\ead{jsuarez@qaisc.com}
\credit{Conceptualization, Methodology, Investigation, Formal analysis, Validation, Supervision, Writing -- original draft}

\author[1]{Adrian Penate-Sanchez}[orcid=0000-0003-2876-3301]
\ead{adrian.penate@ulpgc.es}
\credit{Funding acquisition, Writing -- review \& editing}

\author[1]{Nelson Monzón}[orcid=0000-0003-0571-9068]
\cormark[1]
\ead{nelson.monzon@ulpgc.es}
\credit{Conceptualization, Supervision, Funding acquisition, Project administration, Resources, Writing -- original draft, Writing -- review \& editing}

\affiliation[1]{organization={University of Las Palmas de Gran Canaria (ULPGC)},
  addressline={Campus Universitario de Tafira},
  postcode={35017},
  city={Las Palmas de Gran Canaria},
  country={Spain}}

\affiliation[2]{organization={Qualitas Artificial Intelligence and Science (QAISC)},
  addressline={Parque Científico Tecnológico ULPGC, Edificio Polivalente III, C/ Practicante Ignacio Rodríguez s/n},
  postcode={35017},
  city={Las Palmas de Gran Canaria},
  country={Spain}}

\cortext[cor1]{Corresponding author: nelson.monzon@ulpgc.es}
\fntext[fn1]{These authors contributed equally to this work.}

\begin{abstract}
The performance of object detectors depends on the availability and diversity of representative training data, which are difficult to obtain in complex real-world environments, especially when observations are scarce or environmental configurations are infrequent. We address data scarcity and diversity from a data-centric perspective through a controllable, training-free pipeline for synthetic object-detection augmentation.

The framework combines structured prompt generation, off-the-shelf image synthesis, and open-vocabulary pseudo-labeling to produce annotated synthetic samples. Through configurable attributes such as environment, weather conditions, object category, and quantity, the approach enables controlled diversification of training data without task-specific fine-tuning of the generative or annotation models.

The approach is evaluated across six heterogeneous detection datasets under full-data and low-data regimes and with multiple detector architectures and capacities. Synthetic augmentation improves detection performance in most settings, including a +9.0 pp increase in AP50 on PASCAL VOC and gains of up to +7.2 pp in AP on Vessels \& Boats, an industrial maritime dataset. The benefits are particularly pronounced when real training data are scarce: on PASCAL VOC with 1,000 real images, augmentation improves AP50 by up to +35.4 pp, and on Vessels \& Boats one third of the real images plus synthetic data matches the AP of the full real training set.

We further analyze the synthetic-to-real gap in feature space to investigate why synthetic augmentation is beneficial in some domains but less effective in others. The results suggest that synthetic-data utility depends on both its compatibility with the target distribution and the amount of available real data.
\end{abstract}



\maketitle

\section{Introduction}
\label{sec:intro}

Object detectors deployed in real-world environments must handle diverse visual conditions, yet collecting sufficiently varied and accurately annotated training data is often costly or impractical. Variations in illumination, weather, scene context, and object occurrence make it difficult to capture the full range of conditions encountered in practical applications. This challenge is particularly relevant for object detection, where supervision requires accurate localization of every relevant instance, unlike image classification, for which a single class label is often sufficient. Detectors such as YOLO~\cite{yolo} and RT-DETR~\cite{rtdetr} depend on precise bounding-box annotations, and missing an instance annotation can turn a valid object into an implicit negative example during training. Consequently, obtaining representative detection datasets becomes especially challenging in specialized domains or when relevant scenarios are rarely observed.

To alleviate data limitations in both classification and detection training datasets, data augmentation techniques have been widely adopted. These include geometric transformations~\cite{patchsuffle, patchreordering}, photometric adjustments, pixel erasing strategies~\cite{cutout, randomEraising, hideandseek, gridmask}, or image mixing approaches~\cite{mixup, cutmix, augmix, automix}. While effective, these approaches are constrained to manipulating existing images and cannot produce truly novel visual diversity. From a data-centric perspective, this motivates approaches that can expand the coverage of training distributions by introducing new visual conditions and object configurations, rather than relying exclusively on transformations of already observed samples.

Recent text-to-image models such as Stable Diffusion~\cite{sd3} and FLUX~\cite{flux2024, flux2} make it possible to generate large volumes of synthetic visual data. These capabilities are particularly appealing when collecting real images under certain environmental conditions or for underrepresented object categories is difficult. Prior work such as ALIA~\cite{alia} has shown that generative images can introduce useful diversity, while also demonstrating that prompt construction and generation control strongly affect downstream gains. For object detection, this challenge is amplified because both image content and instance localization must be sufficiently reliable. We therefore consider two complementary control points: the conditioning used before image generation and the annotation performed after generation.

We use a procedural prompt-generation scheme to introduce controlled visual diversity through attributes such as environment, weather condition, object category, and object quantity. This structured configuration also makes it possible to generate additional samples for categories or conditions in which a detector performs poorly. Importantly, the desired configurations can be specified without requiring corresponding annotated real images as spatial guidance, allowing the generation process to explore conditions that may be insufficiently represented in the available training data.

The second control point concerns whether the generated image satisfies the intended semantics and can be annotated automatically. Foundation models such as DINO~\cite{dino} and SAM~\cite{sam}, together with language-grounded variants~\cite{groundingdino,grounded_sam}, provide a practical mechanism for obtaining bounding boxes from textual category prompts. Because the generation stage already constrains the expected semantic content of each image, that prompt-level knowledge can also be exploited during pseudo-labeling to reduce ambiguity. This enables synthetic images to be incorporated into detection training without manually annotating each generated sample, reducing another practical barrier to dataset expansion.

In this work, we propose a fully automatic pipeline for synthetic dataset generation that addresses these issues through a \textbf{one-category-per-image} strategy. By aligning image generation and annotation at the prompt level, the method reduces labeling ambiguity while retaining scalability. The pipeline combines controllable image generation and automatic pseudo-labeling using off-the-shelf models, without requiring task-specific fine-tuning. We systematically evaluate the proposed pipeline across six heterogeneous detection datasets (including an industrial maritime benchmark), multiple detector architectures, and both full-data and low-data regimes, demonstrating its effectiveness across diverse visual domains, particularly when real training data are scarce. Beyond measuring detection performance, we investigate how the benefits of synthetic augmentation relate to the availability of real training data and the compatibility between real and synthetic feature distributions.

\paragraph{Contributions.} The main contributions of this work are:
\begin{itemize}
    \item A fully automatic pipeline for synthetic dataset creation combining structured prompt generation, diffusion-based image synthesis, and grounding-based pseudo-labeling. The approach enables controllable diversification of training data without relying on annotated real images to guide the generation process.

    \item A practical strategy for reducing open-vocabulary grounding ambiguity during automatic pseudo-labeling.

    \item A cross-domain evaluation of synthetic augmentation across full-data and low-data regimes. The experiments assess the contribution of synthetic data under different levels of real-data availability and across multiple detector architectures and capacities. In two specialized domains, a reduced real subset combined with synthetic data matches or exceeds the AP obtained with the complete real training set.

    \item An empirical analysis of how real--synthetic distribution differences relate to downstream detector performance.

    \item Public release of the code, the synthetic datasets with their annotations, and the trained detector weights for the public benchmarks.
\end{itemize}

\section{Related Work}
\label{sec:related}

\subsection{Data Scarcity and Synthetic Augmentation for Object Detection}

A data-centric perspective emphasizes improving the quality, quantity, and representativeness of training data alongside model design~\cite{zha2025datacentric}. Regardless of architecture, supervised detection depends on instance-level annotations from datasets such as MS-COCO~\cite{mscoco}, Open Images~\cite{openimages}, and Objects365~\cite{objects365}, whose construction is costly to reproduce for new domains or categories. Rare object--scene configurations also make representative coverage difficult.

Classical data augmentation addresses data scarcity through geometric and photometric transformations, spatial erasing~\cite{cutout,gridmask}, and image mixing~\cite{mixup,cutmix}. Although useful, such operations primarily recombine or modify existing observations and offer limited control over unobserved object--context combinations. Generative augmentation can instead vary the scene content. For example, Resmini et al.~\cite{genprivatedataset} investigate the construction of synthetic training datasets using generative models for image classification, demonstrating their potential to reduce dependence on real training data, although their approach does not address instance-level object detection. Li et al.~\cite{li2024background_diffusion} use diffusion-based inpainting to diversify objects and, particularly, backgrounds while retaining the annotations of real source images, without fine-tuning the generative model. This preserves localization labels but requires an annotated image as the starting point for each augmentation.

Generating detection-oriented data is not simply a matter of producing realistic images. Liu et al.~\cite{liu2019small_data_detection} address small-data object detection through the joint optimization of a generative model and a detector, demonstrating that optimizing image realism alone does not necessarily improve downstream detection performance. Other approaches construct labeled examples compositionally: DALL-E for Detection~\cite{dalle_detection} separates foreground-object generation from background-context synthesis and combines both sources to construct labeled detection samples. X-Paste~\cite{xpaste} scales copy-paste augmentation by using text-to-image models to synthesize category-specific object instances and CLIP to support instance acquisition and filtering. These routes differ in their annotation mechanisms and reliance on labeled source images.

\subsection{Controllable Synthetic Data Generation and Annotation}

For detection, generative control may be provided by editing real images, prescribing explicit object layouts, or specifying scene attributes through text. DA-Fusion~\cite{da-fusion} performs SDEdit-style edits using Textual Inversion~\cite{textinversion}, while ALIA~\cite{alia} uses Instruct Pix2Pix with LLM-enriched BLIP captions. For camouflaged object detection, CamDiff~\cite{camdiff} synthesizes salient objects in camouflaged scenes to increase robustness. GLIGEN~\cite{gligen} extends pretrained diffusion models with grounding inputs such as bounding boxes, enabling explicit control of object placement. More directly related to our setting, Fang et al.~\cite{fang_controllable_diffusion} propose a detection-specific augmentation pipeline based on controllable diffusion and CLIP-based filtering. Their pipeline preserves spatial guidance derived from annotated real images and explicitly selects generated samples before detector training. These priors constrain object layouts while other visual attributes can vary.

Recent methods further demonstrate the value of task-specific spatial and linguistic control. AeroGen~\cite{tang2025aerogen} fine-tunes a layout-conditioned diffusion model for remote-sensing detection, supporting horizontal and rotated bounding-box layouts and combining generation with diversity-oriented filtering. It provides more explicit placement control than text-only conditioning, at the cost of training a specialized generator. LLM-DiffAug~\cite{jiang2025llmdiffaug} uses LLM-generated prompts, inpainting alignment, and bounding-box constraints to diversify annotated reference images for few-shot detection of novel classes. Its spatial constraints depend on existing images and boxes, but do not inherently require fine-tuning the diffusion generator. That few-shot novel-class protocol differs from our low-data experiments, in which the amount of real training imagery is reduced without defining a novel-class adaptation task.

Other approaches exploit diffusion internals: DiffuMask~\cite{difumask} extracts cross-attention localization cues, while DatasetDM~\cite{datasetdm} routes latent representations through a lightweight decoder. Open-vocabulary Object Segmentation with Diffusion Models~\cite{openvocab_diffseg} instead pairs Stable Diffusion with a learned grounding module that aligns diffusion visual features with textual concepts, allowing generated images to be accompanied by segmentation masks. MosaicFusion~\cite{mosaicfusion} takes a training-free alternative: it generates multiple instances through region-wise conditioning within a single diffusion process and extracts refined instance masks from aggregated cross-attention maps. This compositional control differs from whole-scene prompting. Other detection-oriented approaches incorporate learned task-specific components: InstaGen~\cite{instagen} trains an instance-level grounding head inside the diffusion model; DetDiffusion~\cite{detdiffusion} introduces perception-aware losses and attributes to improve generation for downstream perception; and DiffusionEngine~\cite{diffusionengine} learns a Detection-Adapter over a pre-trained diffusion backbone to generate detection-oriented image--annotation pairs.

Open-vocabulary grounding and segmentation models provide a practical route for annotating generated images without manual bounding-box labeling. Models combining vision and language grounding, including Grounding DINO and Grounded SAM~\cite{groundingdino,grounded_sam}, can localize categories specified through text prompts. However, synthetic-data pipelines must still handle semantic mismatches, false positives, and generated samples that do not faithfully satisfy their conditioning prompts. Whereas attention-based or learned grounding methods obtain labels from the generative process or a task-specific module, external grounding allows image synthesis and annotation to remain separate. One- or two-object prompting also appears in prior diffusion-based grounding work~\cite{openvocab_diffseg}; here, a single target category simplifies class assignment without ruling out multiple instances.

Post-generation quality control provides another design choice. Fang et al.~\cite{fang_controllable_diffusion} use category-calibrated CLIP scores to filter synthetic samples. Auto Cherry-Picker~\cite{autocherrypicker} combines LLM-generated descriptions and layouts with the Composite Layout and Image Score (CLIS), explicitly selecting synthetic data according to estimated downstream utility. More recently, Gen-n-Val~\cite{gennval} uses an LLM to promote high-quality single-object generation and a vision-language model as a validation agent to reject invalid synthetic instances before composing them into scenes. These strategies can improve data selection and label consistency, whereas a pipeline without a dedicated sample-ranking stage trades such curation for operational simplicity; neither choice guarantees error-free labels.

Our approach deliberately follows a simpler alternative. Image generation and annotation remain decoupled: an off-the-shelf diffusion model produces synthetic images, while an independent open-vocabulary grounding model provides pseudo-labels. The one-category-per-image strategy is therefore used as an operational design choice to reduce grounding ambiguity during pseudo-labeling, rather than being presented as a new annotation mechanism. Structured prompts control class, environment, weather, and instance quantity without borrowing a real image's spatial layout for each synthesized sample; both the generator and grounder remain frozen. This is an integration of established capabilities, not a new generative or grounding architecture.

\subsection{Synthetic-to-Real Gap and Data Utility}

The usefulness of generated data is not determined only by visual realism: it also depends on whether the generated samples provide suitable coverage of the target-domain distribution and useful complementary variation. This issue is especially relevant when the same generation pipeline is transferred across domains with very different structural constraints. The present work therefore evaluates synthetic augmentation jointly with a diagnostic analysis of real and synthetic feature distributions rather than assuming that generated data are uniformly beneficial.

Previous work supports treating synthetic-data utility as a joint similarity--diversity problem rather than as a question of realism alone. Yang et al.~\cite{similarity_diversity_da} study augmentation in feature space and show that similarity and diversity contribute differently depending on the dataset and learning setting. Domain Gap Embeddings (DoGE)~\cite{doge} explicitly model discrepancies between source and target distributions and use the resulting representation to steer generation toward a desired target domain.

Recent work further emphasizes that simply making synthetic images more similar to real ones is not necessarily sufficient. Auto Cherry-Picker~\cite{autocherrypicker} reports a positive relationship between its synthetic-data quality metric and downstream performance, while Diffusion Curriculum~\cite{diffusioncurriculum} constructs a continuum between synthetic and real samples through image-guided diffusion and shows that distribution proximity must be balanced against sample diversity and learning difficulty. These results motivate analysing synthetic augmentation jointly in terms of the target-domain distribution, the additional variability introduced by generation, and the amount of real supervision already available. Accordingly, we examine full-data and low-data regimes alongside real--synthetic feature-distribution diagnostics, without treating those diagnostics as proof of a causal relationship with detector accuracy.

\section{Training-Free Synthetic Data Generation Pipeline}
\label{sec:method}

\subsection{Overview}

We propose a fully automatic pipeline for generating pseudo-labeled synthetic datasets for object detection without manual annotation of the generated samples. 
The pipeline combines structured prompt generation, pre-trained text-to-image generation, and Grounded SAM-based pseudo-labeling to produce annotated synthetic samples that can be incorporated into standard object detection training pipelines.

\begin{figure*}[t]
  \centering\leavevmode%
  \includegraphics[width=1\textwidth, keepaspectratio]{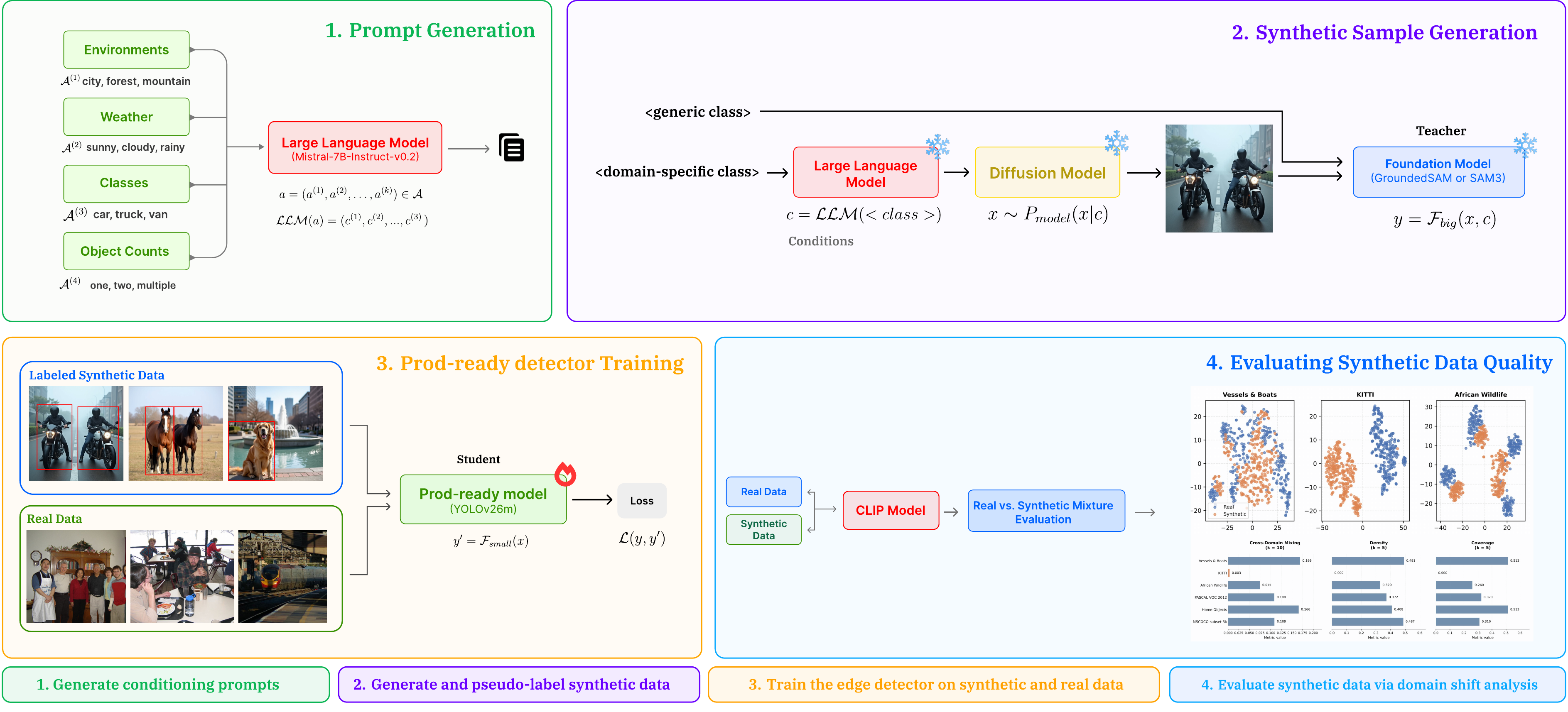}%
  \caption{Overview of the proposed pipeline for automatic synthetic dataset generation and pseudo-labeling, together with its downstream evaluation.}
  \label{fig:pipeline}
\end{figure*}

As illustrated in Figure~\ref{fig:pipeline}, the synthetic-data generation pipeline consists of three stages: (1) prompt generation based on configurable scene attributes, (2) synthetic image generation from those prompts, and (3) automatic annotation using Grounded SAM. The resulting synthetic data are subsequently evaluated through downstream detector training and real-to-synthetic distribution analysis.

\begin{figure*}[t]
  \centering\leavevmode%
  \includegraphics[width=1\textwidth, keepaspectratio]{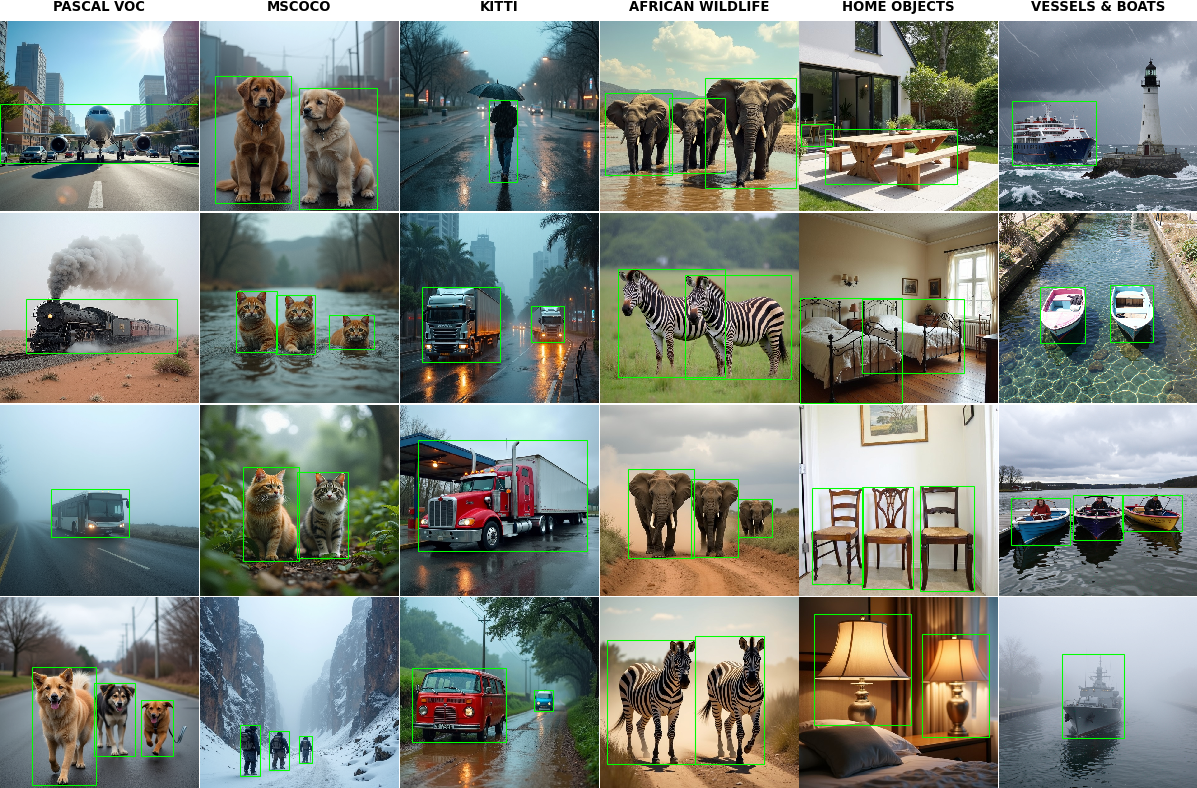}%
  \caption{Overview of multiple images generated by our pipeline across the evaluated datasets, with bounding boxes overlaid on the annotated objects.}
  \label{fig:pipeline-images}
\end{figure*}

This design enables scalable dataset creation without manual supervision, and supports experiments with varying ratios of real and synthetic training data. Several examples of the generated images are presented in Figure \ref{fig:pipeline-images}.

\subsection{Structured Prompt Generation}

Following a data-centric perspective, the content and distribution of the training data are important factors in model performance. Accordingly, controlling what appears in the synthetic images is a key design decision in our pipeline.

We define the dataset through a structured configuration space:
\begin{equation}
\mathcal{A} = \mathcal{A}^{(1)} \times \dots \times \mathcal{A}^{(k)}
\end{equation}
where each element corresponds to a desired image configuration:
\begin{equation}
a \in \mathcal{A}
\end{equation}

A mapping function transforms each configuration into the conditioning variables used to construct a natural-language prompt:
\begin{equation}
f(a) = c.
\end{equation}
The generated image and its pseudo-labels are produced in two separate stages: image synthesis is conditioned on $c$, while annotation is subsequently obtained from the generated image and the known target category.

Concretely, we define four configuration axes: \textit{object class}, \textit{environment}, \textit{weather condition}, and \textit{object quantity}. We iterate over the Cartesian product of these axes and, for each combination, use a Mistral-7B-Instruct model~\cite{mistral7b} to generate a natural language prompt. This procedure provides systematic control over the generated configurations while promoting diversity across scene conditions.

\subsection{Synthetic Image Generation}

We generate all synthetic images using a text-to-image generative model, conditioned exclusively on the structured prompts described in the previous section:

\begin{equation}
x \sim p_\text{model}(x \mid c)
\end{equation}

To increase dataset diversity, we generate multiple images per configuration entry, so that each combination of class, environment, weather, and object count yields several distinct samples. Stochastic sampling in the generative process naturally introduces variability in object appearance, pose, scale, and background texture, even across images sharing the same prompt.

\subsection{Automatic Pseudo-labeling}
\label{sec:pipeline}

Each generated image is automatically annotated using an off-the-shelf open-vocabulary detector, which takes category-level text prompts as input and produces bounding boxes and segmentation masks. This pseudo-labeling approach is the core mechanism enabling fully automatic dataset creation.

\begin{figure}[t]
    \centering
    \includegraphics[width=\columnwidth]{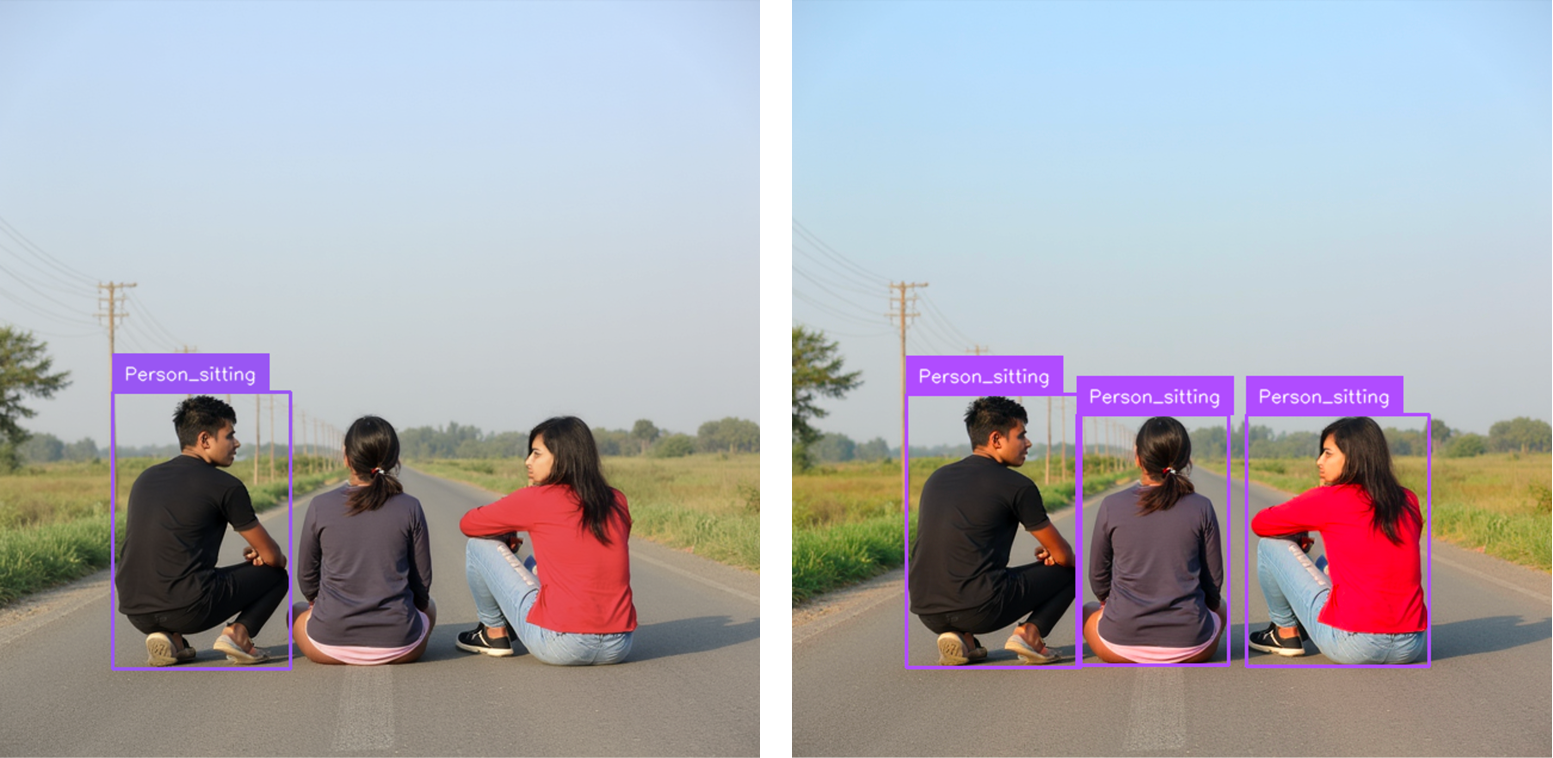}
    \caption{Left: annotation failure when using the domain-specific category \texttt{person\_sitting} directly as the grounding prompt. Right: correct annotation obtained by grounding with the generic category \texttt{person}, exploiting prompt-level knowledge of image content.}
    \label{fig:domain-specific}
\end{figure}

However, applying Grounded SAM naively in multi-category regimes introduces two practical issues. First, the model can produce spurious detections when prompted with multiple category names simultaneously. Second, foundation models may fail to correctly ground domain-specific category names such as \texttt{person\_sitting}, which fall outside their general-purpose vocabulary (see Figure~\ref{fig:domain-specific}, left).

To address both issues, we adopt a \textit{one-category-per-image} generation and annotation strategy. Rather than generating images with multiple object classes and labeling them jointly, we generate images containing a single domain-specific category (e.g., \texttt{person\_sitting}). This strategy leverages the expected semantic content specified by the prompt to guide annotation through a more generic grounding label when needed, as illustrated in Fig.~\ref{fig:domain-specific}.

\section{Experimental Protocol}
\label{sec:experiments}

\subsection{Datasets}
We evaluate our pipeline across six benchmark datasets chosen for their complementary domain, scale, and structural characteristics, as summarized in Table~\ref{tab:datasets_comprehensive_summary}. 

In order to establish a robust foundational baseline, we construct a custom \textit{MSCOCO subset 5K}~\citep{mscoco} featuring 12 common object categories across diverse natural environments, obtained by uniformly sampling 5,000 images at random from the original training set after restricting it to the target categories considered in this study, paired with the full \textit{PASCAL VOC 2012}~\citep{voc2012} dataset, which covers 20 generic classes.

Besides, we evaluate the generalizability of our pipeline under diverse real-world conditions. Therefore, we extend our evaluation to four targeted domains: \textit{KITTI}~\citep{kitti}, covering autonomous driving scenarios; the \textit{African Wildlife}~\citep{africanwildlife} dataset, focusing on fine-grained animal classes in natural habitats; \textit{Home Objects 3K}~\citep{homeobjects}, capturing indoor settings with dense multi-object configurations; and the \textit{Vessels \& Boats} dataset, an industrial benchmark provided by Qualitas Artificial Intelligence and Science for multi-class vessel detection in maritime environments. With 13 vessel categories and 8\,250 annotated object instances, it provides a specialized within-domain detection setting in which different types of vessels must be distinguished within the same maritime domain, complementing the broader generic and specialized benchmarks considered above.

\begin{table*}[t]
\centering
\caption{Structural and distribution characteristics of the evaluated benchmark datasets.}
\label{tab:datasets_comprehensive_summary}

\begin{tabular}{llcccl}
\toprule
\textbf{Dataset} & \textbf{Topic} & \textbf{Train Size} & \textbf{Validation Size} & \textbf{Classes} & \textbf{Instances} \\
\midrule
MSCOCO subset 5K$^{a}$ \citep{mscoco}   & Natural / Multi-class & 5\,000 & 500   & 12 & 24\,179 \\
PASCAL VOC 2012 \citep{voc2012}  & Natural / Multi-class & 5\,717 & 5\,823 & 20 & 27\,450 \\
KITTI \citep{kitti}            & Autonomous Driving    & 5\,985 & 1\,496 & 8  & 40\,570 \\
African Wildlife \citep{africanwildlife} & Wildlife Conservation & 1\,052 & 225   & 4  & 2\,685  \\
Home Objects 3K \citep{homeobjects} & Common Home Objects & 2\,285 & 404   & 12 & 22\,292  \\
Vessels \& Boats$^{b}$    & Maritime Monitoring   & 1\,503 & 375   & 13 & 8\,250  \\
\bottomrule
\end{tabular}

\par\vspace{0.5ex}\footnotesize $^{a}$ Filtered custom subset created due to computational resource constraints, containing exclusively the following target classes: \texttt{boat}, \texttt{zebra}, \texttt{tv}, \texttt{airplane}, \texttt{car}, \texttt{truck}, \texttt{train}, \texttt{person}, \texttt{potted plant}, \texttt{dog}, \texttt{cat}, and \texttt{horse}.

\par\vspace{0.5ex}\footnotesize $^{b}$ Vessels \& Boats is an industrial dataset provided by the company Qualitas Artificial Intelligence and Science.

\end{table*}

\subsection{Synthetic Data Generation Setup}
\label{sec:synth_data_gen_setup}
Image synthesis was tailored across datasets to balance computational throughput and generative fidelity using the FLUX model family. For \textit{PASCAL VOC 2012} and \textit{KITTI}, which demanded the highest volume of synthetic instances, we deployed an FP8-quantized version of \textbf{FLUX.1-dev}. This quantization strategy accelerated inference cycles and minimized VRAM overhead, ensuring the entire model footprint fit within a single GPU memory boundary. Conversely, for the specialized domains of \textit{African Wildlife} and \textit{Home Objects 3K}, we utilized the unquantized, full-precision \textbf{FLUX.1-dev} model to preserve fine-grained semantic details.

For the highly challenging \textit{Vessels \& Boats} benchmark, images were synthesized using the advanced \textbf{FLUX.2-klein-9B}~\cite{flux2} architecture. Finally, to optimize computational efficiency and eliminate redundant generation cycles, the synthetic assets for the \textit{MSCOCO subset 5K} were reused from the overlapping semantic categories previously generated for the PASCAL VOC, African Wildlife, and KITTI domains.

\subsection{Object Detectors and Training}
We evaluate our pipeline across two state-of-the-art families of object detectors: YOLO26~\citep{yolo26} (specifically the Nano \textit{n}, Medium \textit{m}, and Extra-Large \textit{x} variants) and the real-time transformer RT-DETR~\citep{rtdetr} (variants R50 and Large). All detector variants are trained from scratch so that the comparison emphasizes changes in the training-data composition rather than differences in transferred detector weights.

\subsection{Evaluation Protocol and Metrics}

We evaluate the contribution of synthetic augmentation under two complementary training regimes. In the \textit{full-data regime}, detectors are trained using the complete real training set of each dataset, either independently or combined with synthetic images. In the \textit{low-data regime}, the amount of real training data is reduced to a dataset-specific subset, and the same real-only and real-plus-synthetic configurations are compared. This protocol allows us to assess the effectiveness of synthetic augmentation under different levels of real-data availability. The specific dataset sizes and synthetic augmentation volumes are reported in Tables~\ref{tab:full_data} and~\ref{tab:lowdata}.

Validation partitions remain strictly frozen across all experimental trials to ensure methodological fairness. All reported metrics are computed on the validation sets.

We report standard object detection metrics, specifically $\text{AP}_{50}$ and AP averaged across IoU thresholds from $0.50$ to $0.95$. Absolute performance deltas ($\Delta$) are computed directly against their respective real-only baselines.

\subsection{Real-to-Synthetic Distribution Analysis}
\label{sec:domain-gap-analysis}

To investigate how real--synthetic distribution differences relate to the effectiveness of synthetic augmentation, we analyze both domains in a shared visual-semantic feature space. Image representations are extracted using a pre-trained CLIP model~\cite{clip}. The resulting 512-dimensional embeddings are L2-normalized, yielding a joint feature matrix $\mathbf{E}\in\mathbb{R}^{2n\times512}$, where $n$ denotes the number of sampled images per domain. All clustering, distance computations, and quantitative domain comparisons are performed in this original normalized CLIP space using Euclidean distance.

We partition the real-domain embeddings into $k$ clusters using $k$-means, minimizing the within-cluster sum of squares:

\begin{equation}
\arg\min_{\mathbf{C}}
\sum_{j=1}^{k}
\sum_{\mathbf{e}\in S_j}
\|\mathbf{e}-\mathbf{c}_j\|^2,
\end{equation}

where $\mathbf{c}_j$ represents the centroid of cluster $j$. The number of clusters is selected independently for each dataset using the elbow method, evaluating the inertia curve for $k\in\{1,\ldots,12\}$ and identifying the point of maximum deviation from the line connecting its normalized endpoints.

Synthetic embeddings are subsequently assigned to their nearest real-domain centroid:

\begin{equation}
l(\mathbf{e}_s)=
\arg\min_{j\in\{1,\ldots,k\}}
\|\mathbf{e}_s-\mathbf{c}_j\|^2.
\end{equation}

For visualization, we jointly project the real and synthetic embeddings into two dimensions using t-SNE~\cite{tsne}, which minimizes the Kullback--Leibler divergence between high- and low-dimensional neighborhood distributions. This representation allows us to examine two complementary perspectives. The \textit{Domain View} displays the spatial distribution of real and synthetic samples, highlighting their overlap or separation in the projected space. The \textit{Cluster View} instead represents both domains according to the clusters obtained from real CLIP embeddings, providing an indication of synthetic coverage across real-data partitions. These projections are used exclusively for qualitative visualization, since t-SNE does not necessarily preserve global distances or cluster geometry.

To complement the visual analysis, we compute three neighborhood-based metrics directly in the original CLIP space. First, \emph{Cross-Domain Mixing} measures the average proportion of nearest neighbors belonging to the opposite domain, following the general principle of neighborhood-based domain-mixing analysis~\cite{buttner2019kbet}. For the balanced joint set $X=X_{\mathrm{real}}\cup X_{\mathrm{synth}}$, we define:

\begin{equation}
M=\frac{1}{2n}\sum_{i=1}^{2n}
\frac{1}{k_m}
\sum_{j\in\mathcal{N}_{k_m}(i)}
\mathbb{I}[d_i\neq d_j],
\end{equation}

where $\mathcal{N}_{k_m}(i)$ contains the $k_m=10$ nearest neighbors of sample $i$, excluding itself, and $d_i$ denotes its domain label. Values approaching zero indicate strong local domain separation, whereas values around $0.5$ indicate substantial neighborhood mixing under balanced sampling.

Second, we adopt the \emph{Density} and \emph{Coverage} metrics proposed by Naeem et al.~\cite{naeem2020reliable}, using $k_d=5$ nearest neighbors to define local neighborhoods around real samples. Let $\rho_{k_d}(r)$ denote the distance from a real embedding $r$ to its $k_d$-th nearest real neighbor, excluding itself. Density is defined as:

\begin{equation}
\mathrm{Density}=
\frac{1}{k_d n}
\sum_{s\in X_{\mathrm{synth}}}
\sum_{r\in X_{\mathrm{real}}}
\mathbb{I}
\left[
\|s-r\|\leq\rho_{k_d}(r)
\right].
\end{equation}

Density measures how extensively synthetic samples fall within real-data neighborhoods. Higher values indicate greater local compatibility, although the metric is not bounded by one.

Coverage measures the fraction of real samples whose local neighborhoods contain at least one synthetic sample:

\begin{equation}
\mathrm{Coverage}=
\frac{1}{n}
\sum_{r\in X_{\mathrm{real}}}
\mathbb{I}
\left[
\min_{s\in X_{\mathrm{synth}}}
\|r-s\|\leq\rho_{k_d}(r)
\right].
\end{equation}

Coverage ranges from zero to one, with higher values indicating broader representation of the real distribution by synthetic samples.

Together, these metrics characterize local domain mixing, synthetic proximity to real-data neighborhoods, and the coverage of real samples. They are used as descriptive indicators of distribution compatibility rather than direct predictors of downstream detection performance.

\subsection{Implementation Details}
The development, data generation, and detector training pipelines were executed across two complementary hardware environments: a local workstation equipped with an AMD Ryzen 5 2600X CPU, 90~GB of system RAM, an NVIDIA GeForce RTX 3090 (24~GB), and an NVIDIA GeForce RTX 4060~Ti (16~GB); and a high-performance computing server configured with eight NVIDIA GeForce RTX 3060 GPUs (8~GB each) operated in parallel.

All downstream object-detection experiments were implemented using the Ultralytics framework (v8.4.14). The evaluated YOLO26 variants (\textit{n}, \textit{m}, and \textit{x}) and RT-DETR variants were trained for up to 500 epochs using an input resolution of $640\times640$ pixels. Unless otherwise stated, the remaining training hyperparameters were left at the framework defaults. The same detector initialization and training configuration were used for each real-only baseline and its corresponding real-plus-synthetic experiment, such that the composition of the training dataset was the experimental factor being modified.

Automatic pseudo-labeling was implemented using \allowbreak \texttt{autodistill-grounded-sam} v0.1.2. Grounded SAM was instantiated using the default model configuration and inference thresholds provided by the library. Following the one-category-per-image strategy described in Sec.~\ref{sec:pipeline}, each generated image was processed using a single grounding prompt. When domain-specific class names were not reliably grounded, they were mapped to a more generic semantic concept for localization while preserving the original target class in the resulting annotations. For example, \texttt{person\_sitting} and \texttt{pedestrian} were grounded as \texttt{person}, while domain-specific vessel categories such as \texttt{sailboat}, \texttt{tugboat}, and \texttt{fishing boat} were grounded as \texttt{boat}. Non-maximum suppression was subsequently applied to the resulting detections before conversion to YOLO-format annotations.

For the real-to-synthetic distribution analysis described in Sec.~\ref{sec:domain-gap-analysis}, we randomly sampled $n=300$ real and $n=300$ synthetic training images from each dataset, using a fixed random seed of 42. Image embeddings were extracted using the pre-trained CLIP ViT-B/32 model (\allowbreak\texttt{openai/clip-vit-base-patch32}).

The dataset-specific FLUX configurations used for image synthesis are described in Sec.~\ref{sec:synth_data_gen_setup}. In particular, the experiments used models from the Black Forest Labs FLUX family, including \nolinkurl{black-forest-labs/FLUX.1-dev} and \nolinkurl{black-forest-labs/FLUX.2-klein-9B}, depending on the target dataset. Prompts were generated with \allowbreak\texttt{mistralai/Mistral-7B-Instruct-v0.2}~\cite{mistral7b}. The generative and pseudo-labeling models remained frozen throughout the experiments, with no task-specific fine-tuning required by the proposed pipeline.

For reproducibility, the complete implementations for prompt construction, synthetic image generation, automatic annotation, dataset preparation, detector training, and evaluation are publicly available\footnote{\url{https://github.com/josericardopenase/training-free-synthetic-data-object-detection}}. The synthetic datasets generated for the public benchmarks, with their annotations, and the corresponding trained detector weights are available at \url{https://doi.org/10.5281/zenodo.24397025}.
\section{Experimental Results}
\label{sec:results}

\subsection{Full-Data Regime}
\begin{table*}[t]
\centering
\caption{Detection performance in the full-data regime using the complete real training sets, with and without synthetic augmentation. Values in parentheses indicate absolute performance changes in percentage points (pp) relative to the corresponding real-only baseline.}
\label{tab:full_data}
\footnotesize
\begin{tabular*}{\textwidth}{@{\extracolsep{\fill}}llcccc@{}}
\toprule
\textbf{Dataset (+Synthetic Images)} & \textbf{Model} & \textbf{AP50} & \textbf{AP50 (Synth)} & \textbf{AP} & \textbf{AP (Synth)} \\
\midrule

\multirow{5}{*}{VOC 2012 \textbf{(+16k)}}
& YOLO26-n   & 59.4 & \textbf{68.4} (+9.0) & 42.2 & \textbf{50.5} (+8.3) \\
& YOLO26-m   & 70.4 & \textbf{76.0} (+5.6) & 54.1 & \textbf{60.5} (+6.4) \\
& YOLO26-x   & 71.6 & \textbf{76.9} (+5.3) & 55.6 & \textbf{62.6} (+7.0) \\
& RT-DETR-L   & 68.4 & \textbf{74.1} (+5.7) & 50.7 & \textbf{56.3} (+5.6) \\
& RT-DETR-R50 & 71.8 & \textbf{76.2} (+4.4) & 54.2 & \textbf{59.3} (+5.1) \\
\midrule

\multirow{2}{*}{MSCOCO subset 5K \textbf{(+8k)}}
& YOLO26-n   & 46.9 & \textbf{51.3} (+4.4) & 29.3 & \textbf{33.6} (+4.3) \\
& YOLO26-m   & 52.5 & \textbf{58.9} (+6.4) & 35.3 & \textbf{40.3} (+5.0) \\
\midrule

\multirow{3}{*}{KITTI \textbf{(+16k)}}
& YOLO26-n   & \textbf{90.4} & 84.5 (--5.9) & \textbf{69.2} & 60.4 (--8.8) \\
& YOLO26-m   & 93.3 & \textbf{94.0} (+0.7) & 77.2 & \textbf{77.5} (+0.3) \\
& YOLO26-x   & 94.2 & \textbf{94.9} (+0.7) & 78.8 & \textbf{79.9} (+1.1) \\
\midrule

\multirow{3}{*}{African Wildlife \textbf{(+2k)}}
& YOLO26-n   & 90.1 & \textbf{94.6} (+4.5) & 73.7 & \textbf{81.0} (+7.3) \\
& YOLO26-m   & 94.0 & \textbf{96.1} (+2.1) & 78.9 & \textbf{85.4} (+6.5) \\
& YOLO26-x   & 92.8 & \textbf{95.5} (+2.7) & 77.8 & \textbf{86.0} (+8.2) \\
\midrule

\multirow{2}{*}{Home Objects 3K \textbf{(+3k)}}
& YOLO26-n   & 63.0 & \textbf{64.2} (+1.2) & 42.2 & \textbf{44.3} (+2.1) \\
& YOLO26-m   & 66.0 & \textbf{70.2} (+4.2) & 46.9 & \textbf{51.3} (+4.4) \\
\midrule

\multirow{2}{*}{Vessels \& Boats \textbf{(+9,216)}}
& YOLO26-n   & 47.8 & \textbf{52.8} (+5.0) & 30.2 & \textbf{37.4} (+7.2) \\
& YOLO26-m   & 53.3 & \textbf{59.1} (+5.8) & 36.6 & \textbf{43.8} (+7.2) \\
\bottomrule

\end{tabular*}
\end{table*}

We first evaluate whether synthetic data provides noticeable gains when the full real training set is available. Table~\ref{tab:full_data} reports comprehensive empirical results across six benchmarks exhibiting diverse domain characteristics: PASCAL VOC 2012, the MSCOCO subset, KITTI, African Wildlife, Home Objects 3K, and Vessels \& Boats. These real training sets are systematically supplemented with varying volumes of synthetic images generated by our proposed pipeline.

\begin{figure}[t]
    \centering
    \includegraphics[width=1\linewidth]{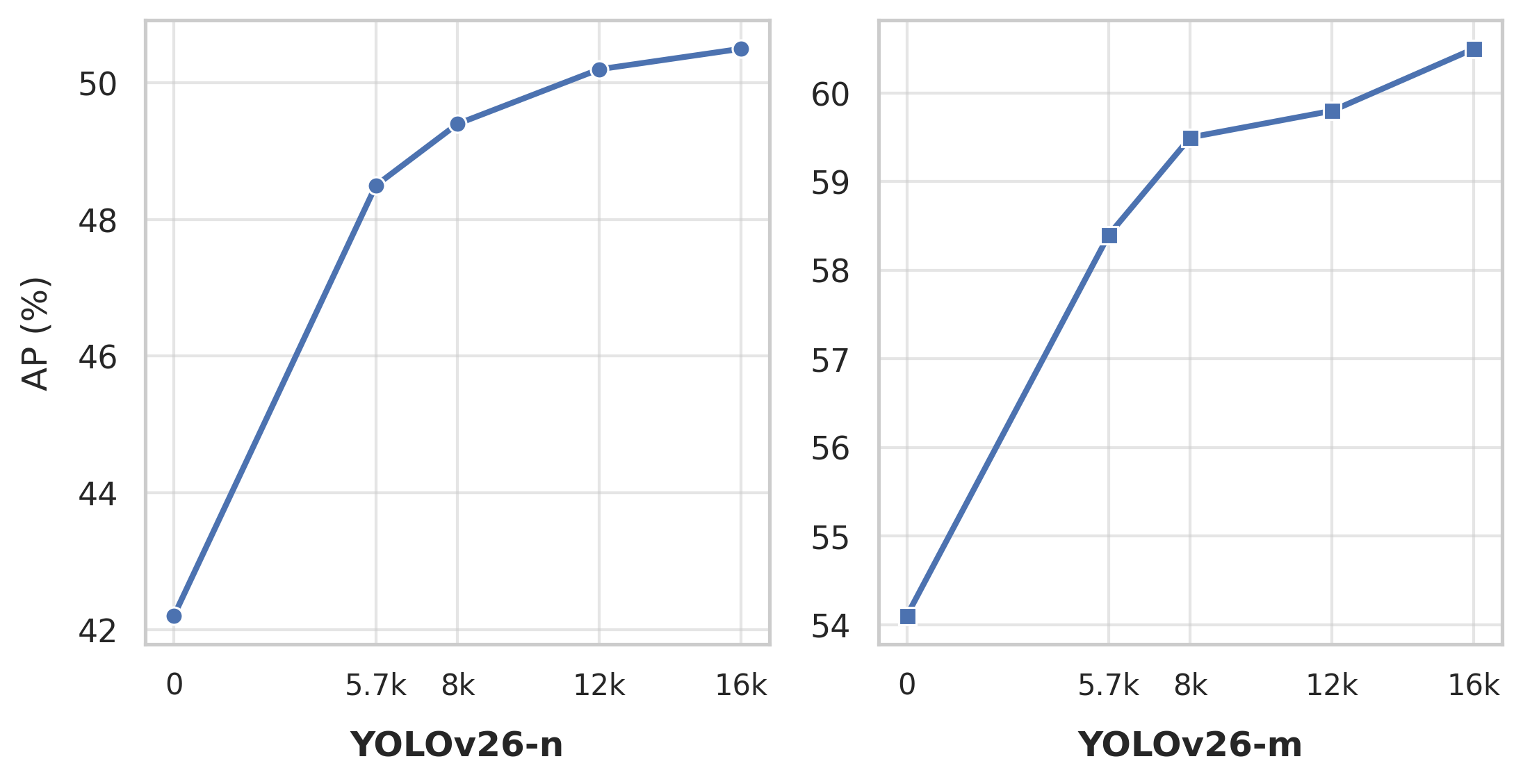}
    \caption{Empirical scaling trends on VOC 2012 using the full real-data baseline augmented with incremental volumes of synthetic images ($S$). AP is reported independently for the lightweight YOLO26-n (left) and the mid-sized YOLO26-m (right) architectures. Performance increases as additional synthetic images are incorporated, with smaller marginal gains at the largest evaluated synthetic-data volumes.}
    \label{fig:voc_scaling_trends}
\end{figure}

Synthetic data augmentation provides consistent and substantial absolute improvements on VOC~2012 across all evaluated detector families. The most pronounced advantage is observed in the lightweight YOLO26-n model, which achieves a maximum absolute gain of $+9.0$\,pp in $\text{AP}_{50}$ and $+8.3$\,pp in AP. Improvements are also preserved as model capacity increases, with AP gains of $+7.0$\,pp for YOLO26-x and $+5.6$\,pp for RT-DETR-L. These results indicate that the benefits of synthetic augmentation are not limited to lightweight detectors, as improvements are also observed for larger YOLO26 and RT-DETR variants. Furthermore, the scaling experiments conducted on YOLO26-n show a monotonic increase in performance as additional synthetic images are incorporated, with smaller marginal gains at the largest evaluated synthetic-data volumes. This trend is illustrated in Fig.~\ref{fig:voc_scaling_trends}.

\begin{figure*}[t!]
    \centering
    \includegraphics[width=1.0\linewidth]{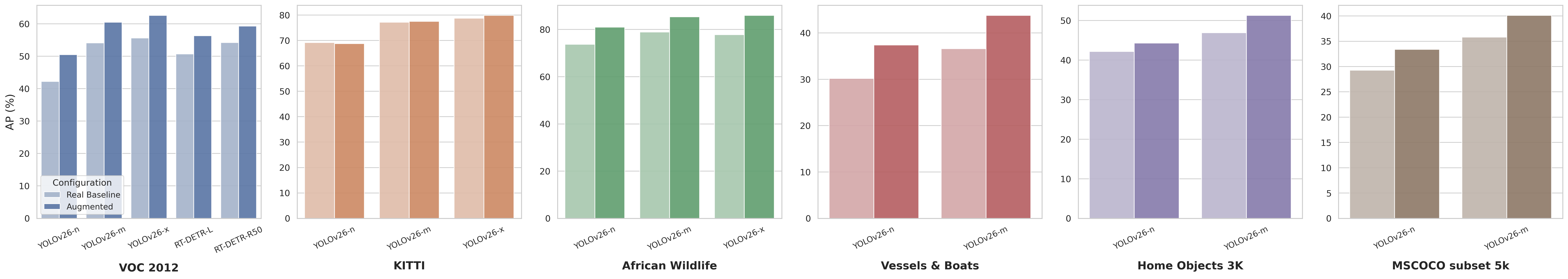}
    \caption{Comparison of downstream AP performance across the detector variants evaluated for each dataset. Solid bars contrast the real-only baseline with the corresponding configuration augmented using the maximum evaluated number of synthetic images reported in Table~\ref{tab:full_data}. RT-DETR variants are shown only for VOC~2012, and YOLO26-x is shown only for the datasets on which that variant was evaluated.}
    \label{fig:detector_comparison}
\end{figure*}

Concurrently, the specialized target domains exhibit distinct performance patterns. On Vessels \& Boats, augmenting the real training set with 9\,216 synthetic images produces substantial absolute improvements across the evaluated model sizes: YOLO26-n increases by $+5.0$\,pp in $\text{AP}_{50}$ and $+7.2$\,pp in AP, while YOLO26-m improves by $+5.8$\,pp in $\text{AP}_{50}$ and $+7.2$\,pp in AP. African Wildlife also shows consistent gains across all evaluated configurations, reaching a maximum increase of $+8.2$\,pp in AP for YOLO26-x. These patterns are summarized in Fig.~\ref{fig:detector_comparison}, which compares the real-only and augmented configurations for the detector variants available in each dataset.

Conversely, the effect of synthetic augmentation is limited or negative on the automotive KITTI dataset. While the medium and extra-large variants show only marginal positive changes, with YOLO26-x reaching $+1.1$\,pp in AP, YOLO26-n decreases by $-5.9$\,pp in $\text{AP}_{50}$ and $-8.8$\,pp in AP. This result is consistent with the stronger real--synthetic distribution gap observed for KITTI in Section~\ref{sec:domain-gap-results}, suggesting that lightweight detectors may be particularly sensitive to synthetic samples that do not reproduce the highly constrained visual characteristics of the target domain.


\subsection{Low-Data Regime}
\begin{table*}[t]
\centering
\caption{Low-data regime using dataset-specific reduced real subsets and the maximum evaluated synthetic augmentation volume. Values in parentheses indicate absolute performance gains in percentage points (pp) relative to the corresponding reduced real-only baseline.}
\label{tab:lowdata}
\footnotesize
\begin{tabular*}{\textwidth}{@{\extracolsep{\fill}}llcccc@{}}
\toprule
\textbf{Dataset (real data, +Synthetic Images)} & \textbf{Model} & \textbf{AP50} & \textbf{AP50 (Synth)} & \textbf{AP} & \textbf{AP (Synth)} \\
\midrule

\multirow{3}{*}{VOC 2012 \textbf{(1000, +16k)}}
& YOLO26-n & 17.2 & \textbf{52.6} (+35.4) & 8.4  & \textbf{36.7} (+28.3) \\
& YOLO26-m & 33.6 & \textbf{60.3} (+26.7) & 21.2 & \textbf{46.3} (+25.1) \\
& YOLO26-x & 31.0 & \textbf{63.7} (+32.7) & 20.2 & \textbf{48.9} (+28.7) \\
\midrule

\multirow{2}{*}{MSCOCO subset 5K \textbf{(800, +8k)}}
& YOLO26-n & 19.1  &  \textbf{33.9} (+14.8) & 8.8  & \textbf{21.7} (+12.9)  \\
& YOLO26-m &  22.1 & \textbf{41.6} (+19.5) & 12.4 & \textbf{27.7} (+15.3)  \\

\midrule
\multirow{3}{*}{KITTI \textbf{(1000, +16k)}}
& YOLO26-n & 47.4 & \textbf{55.3} (+7.9)  & 28.5 & \textbf{35.0} (+6.5)  \\
& YOLO26-m & 68.2 & \textbf{69.8} (+1.6)  & 48.1 & \textbf{50.1} (+2.0)  \\
& YOLO26-x & 69.0 & \textbf{69.6} (+0.6)  & 49.2 & \textbf{51.7} (+2.5)  \\
\midrule

\multirow{3}{*}{African Wildlife \textbf{(500, +2k)}}
& YOLO26-n & 84.1 & \textbf{91.5} (+7.4) & 62.6 & \textbf{75.0} (+12.4) \\
& YOLO26-m & 86.0 & \textbf{94.8} (+8.8) & 68.0 & \textbf{82.2} (+14.2) \\
& YOLO26-x & 87.6 & \textbf{96.1} (+8.5) & 68.3 & \textbf{84.4} (+16.1) \\

\midrule

\multirow{2}{*}{Home Objects 3K \textbf{(500, +3k)}}
& YOLO26-n & 36.9  &  \textbf{49.9} (+13.0) & 21.7 &  \textbf{32.2} (+10.5) \\
& YOLO26-m & 45.2  & \textbf{53.9} (+8.7)  & 28.8 &  \textbf{36.7} (+7.9) \\

\midrule

\multirow{2}{*}{Vessels \& Boats \textbf{(500, +9,216)}}
& YOLO26-n   & 23.3 & \textbf{43.2} (+19.9) & 14.3 & \textbf{30.4} (+16.1) \\
& YOLO26-m   & 27.6 & \textbf{48.9} (+21.3) & 17.4 & \textbf{36.4} (+19.0) \\

\bottomrule

\end{tabular*}
\end{table*}

We next evaluate the practically relevant scenario of training object detectors under severe data constraints, using dataset-specific reduced real subsets ranging from 500 to 1\,000 images. Detailed quantitative results for all evaluated low-data benchmarks are reported in Table~\ref{tab:lowdata}.

\begin{figure}[t]
    \centering
    \includegraphics[width=1\linewidth]{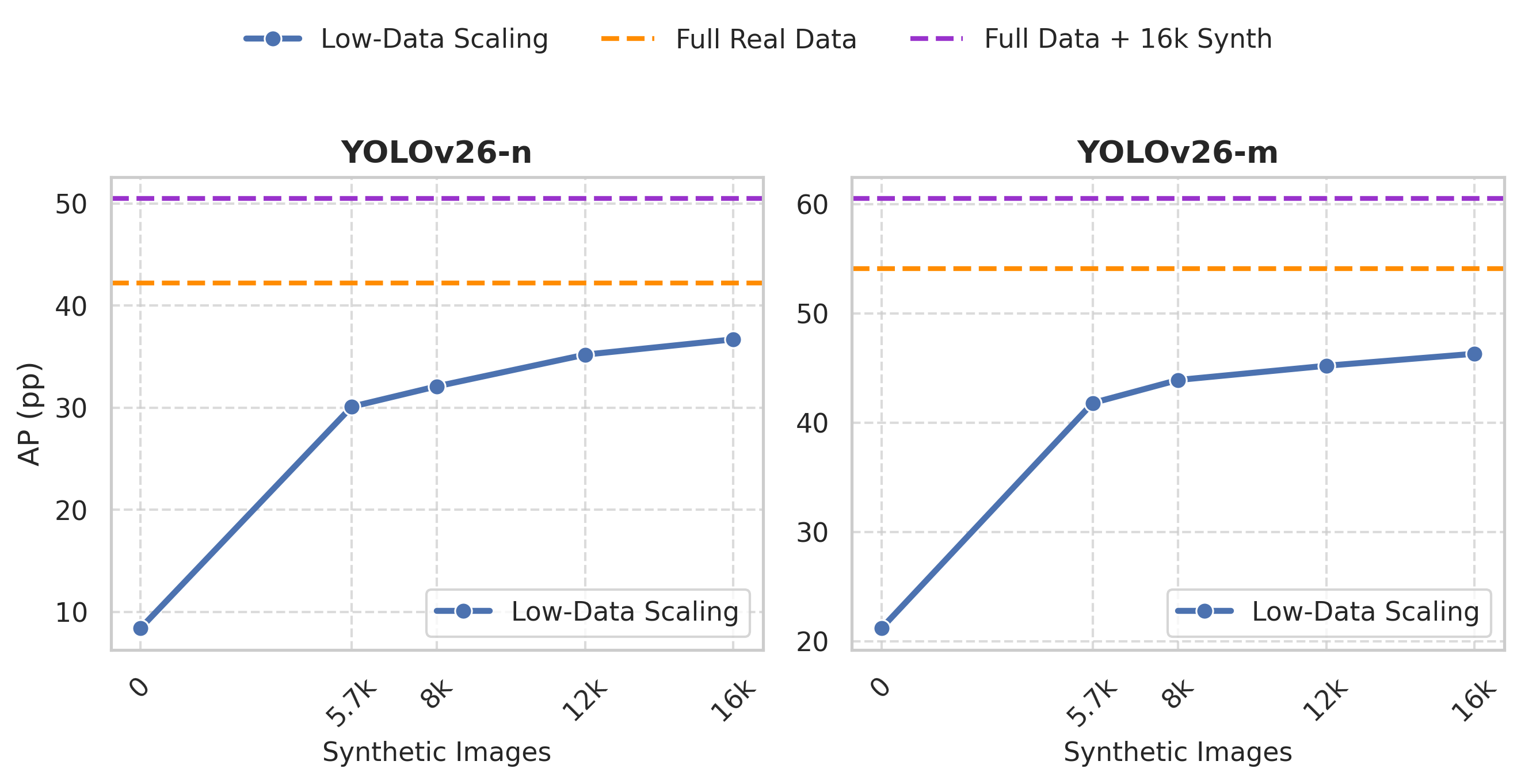}
    \caption{Scaling behavior on VOC~2012 in the low-data regime using 1,000 real training images. The blue curves show detector performance as additional synthetic images are incorporated. The orange dashed line indicates the full-data real-only reference, while the purple dashed line indicates the corresponding full-data configuration augmented with 16,000 synthetic images.}
    \label{fig:low_data_scaling}
\end{figure}

The largest improvements are observed on VOC~2012. With only 1\,000 real training images, YOLO26-n increases from 8.4 to 36.7 AP after adding 16\,000 synthetic images, corresponding to an absolute gain of $+28.3$\,pp ($+35.4$\,pp in $\text{AP}_{50}$). Similar gains are observed for the larger variants: YOLO26-m improves by $+25.1$\,pp in AP, while YOLO26-x increases from 20.2 to 48.9 AP ($+28.7$\,pp). The scaling behavior is further illustrated in Fig.~\ref{fig:low_data_scaling}, showing that synthetic augmentation progressively reduces the performance gap between the reduced-data setting and the full-data references as additional synthetic images are introduced.

Substantial improvements are also observed across the other low-data benchmarks. On the MSCOCO subset, synthetic augmentation increases AP by $+12.9$\,pp and $+15.3$\,pp for YOLO26-n and YOLO26-m, respectively. African Wildlife shows consistent gains across all evaluated model capacities, reaching $+16.1$\,pp AP for YOLO26-x. Home Objects 3K similarly benefits from augmentation, with improvements of $+10.5$\,pp and $+7.9$\,pp AP for the nano and medium variants.

The Vessels \& Boats dataset also shows substantial benefits under limited real-data availability. Using only 500 real training images, augmentation with 9\,216 synthetic images increases AP from 14.3 to 30.4 for YOLO26-n and from 17.4 to 36.4 for YOLO26-m, corresponding to absolute improvements of $+16.1$\,pp and $+19.0$\,pp, respectively. The corresponding gains in $\text{AP}_{50}$ reach $+19.9$\,pp and $+21.3$\,pp. These results extend the improvements observed in the generic benchmarks to a specialized maritime detection setting.

Comparing these results with the full-data real-only baselines of Table~\ref{tab:full_data} shows how much real data the synthetic images can offset. On Vessels \& Boats, detectors trained with 500 of the 1\,503 real images plus synthetic data reach the AP of the detectors trained on the complete real set (30.4 versus 30.2 for YOLO26-n and 36.4 versus 36.6 for YOLO26-m), although $\text{AP}_{50}$ remains lower (43.2 and 48.9 versus 47.8 and 53.3). On African Wildlife, detectors trained with 500 of the 1\,052 real images plus synthetic data exceed the full-data real-only baselines in both metrics for the three variants. On VOC~2012, 1\,000 of the 5\,717 real images plus synthetic data recover between 86\% and 88\% of the full-data AP.

KITTI exhibits a particularly notable change relative to the full-data regime. Whereas synthetic augmentation degrades the full-data YOLO26-n baseline, under the low-data setting it improves AP by $+6.5$\,pp and $\text{AP}_{50}$ by $+7.9$\,pp. Smaller but positive AP gains are also observed for YOLO26-m ($+2.0$\,pp) and YOLO26-x ($+2.5$\,pp). Overall, the low-data experiments show that the relative benefit of synthetic augmentation becomes substantially larger when real training data are limited, although the magnitude of the improvement remains dependent on the target dataset and detector configuration.

\subsection{Synthetic-to-Real Distribution Analysis}
\label{sec:domain-gap-results}

\begin{figure*}[t]
    \centering
    \includegraphics[width=1\linewidth]
    {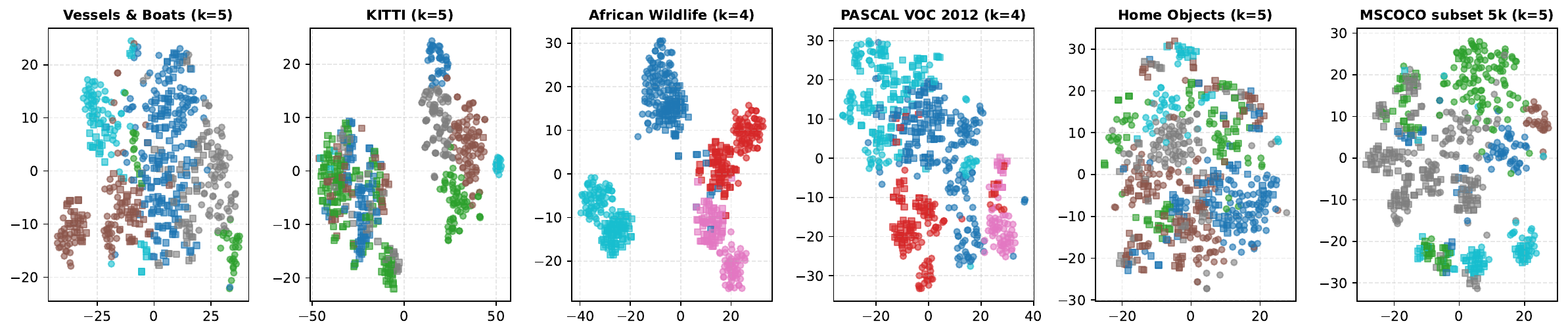}
    \caption{Cluster View of the real and synthetic CLIP embedding distributions after joint t-SNE projection. Cluster assignments are obtained using $k$-means fitted exclusively to real embeddings in the original normalized CLIP space, with the number of clusters selected independently for each dataset using the elbow method. Synthetic samples are assigned to their nearest real-data centroid. Real samples are represented as circles and synthetic samples as squares.}
    \label{fig:tsne-cluster-view}
\end{figure*}

\begin{figure*}[t]
    \centering
    \includegraphics[width=1\linewidth]
    {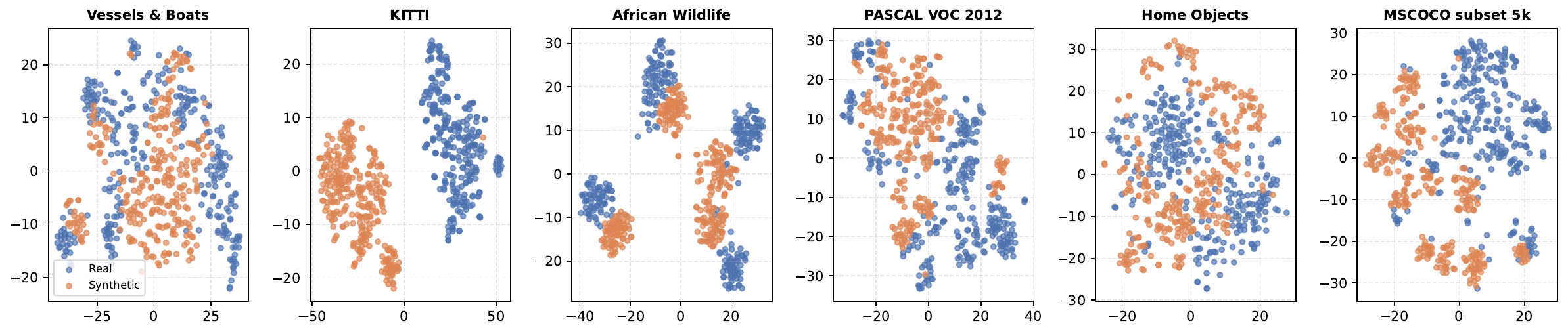}
    \caption{Domain View of real and synthetic CLIP embeddings projected using t-SNE across Vessels \& Boats, KITTI, African Wildlife, PASCAL VOC 2012, Home Objects 3K, and MSCOCO subset 5K (left to right). Real samples are shown in blue and synthetic samples in orange. Each dataset contains 300 real and 300 synthetic images.}
    \label{fig:tsne-domain-view}
\end{figure*}

\begin{figure*}[t]
    \centering
    \includegraphics[width=1\linewidth]
    {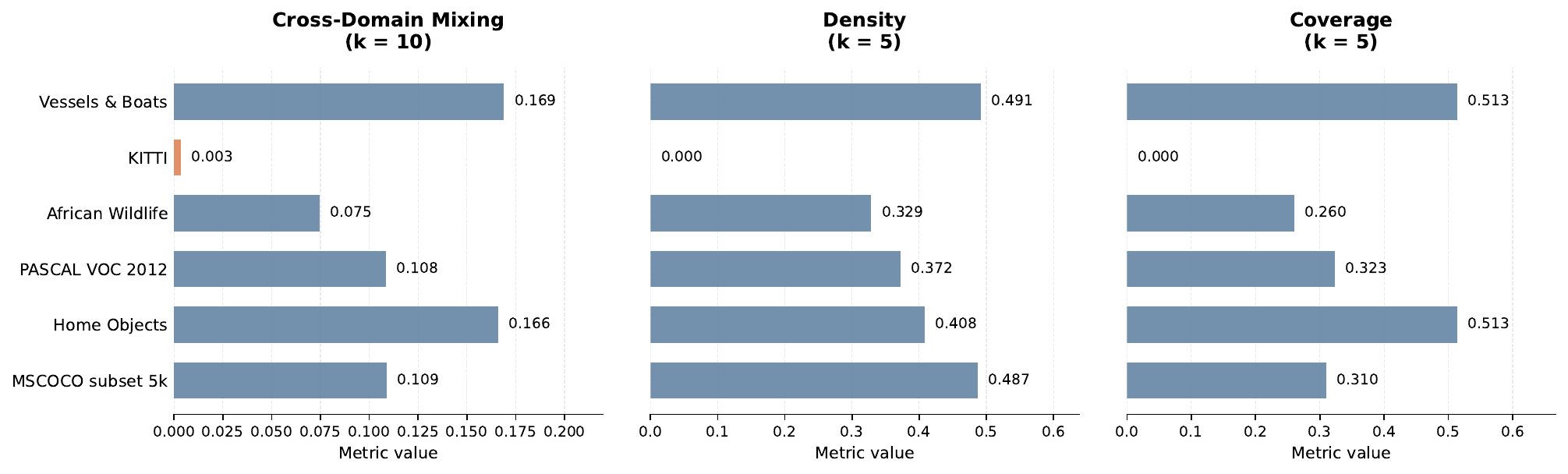}
    \caption{Quantitative real-to-synthetic distribution analysis across the six datasets using L2-normalized CLIP embeddings. Cross-Domain Mixing ($k=10$) measures the fraction of nearest neighbors belonging to the opposite domain; Density ($k=5$) measures synthetic presence within real-data neighborhoods; and Coverage ($k=5$) measures the fraction of real samples whose neighborhoods contain synthetic samples. Higher values indicate greater local overlap or coverage, but do not necessarily imply higher downstream detection performance. Each metric is displayed on an independent horizontal scale.}
    \label{fig:domain-gap-metrics}
\end{figure*}

To examine how real--synthetic distribution differences relate to downstream augmentation performance, we analyze the CLIP embedding distributions using the protocol described in Sec.~\ref{sec:domain-gap-analysis}. The Domain and Cluster Views (Figs.~\ref{fig:tsne-domain-view} and~\ref{fig:tsne-cluster-view}) provide complementary visualizations of the real and synthetic samples, while the quantitative neighborhood metrics characterize their local proximity and coverage in the original feature space (see Fig.~\ref{fig:domain-gap-metrics}).

Among the evaluated datasets, KITTI exhibits the most pronounced separation between real and synthetic samples. This is evident in the t-SNE projections and is supported by a Cross-Domain Mixing score of only $0.003$, compared with $0.075$--$0.169$ for the remaining datasets. Both Density and Coverage are also $0.000$, indicating that no synthetic samples fall within the real-data neighborhoods defined by the five-nearest-neighbor criterion. This substantial distribution gap coincides with the largest performance degradation observed in the full-data experiments, where YOLO26-n loses $8.8$ percentage points in AP after synthetic augmentation (Table~\ref{tab:full_data}).

In contrast, Vessels \& Boats exhibits greater proximity between both distributions, with Mixing, Density, and Coverage scores of $0.169$, $0.491$, and $0.513$, respectively. This dataset also achieves substantial improvements in the full-data regime, reaching $+7.2$ percentage points in AP for both evaluated detectors. PASCAL VOC 2012 and the MSCOCO subset show intermediate levels of real--synthetic overlap, while maintaining positive augmentation gains across their evaluated detector configurations. These observations illustrate that useful synthetic augmentation can occur across different degrees of distributional similarity.

However, the relationship between these distribution metrics and detection performance is not uniform across datasets. Home Objects 3K exhibits relatively high neighborhood overlap, with Mixing and Coverage scores of $0.166$ and $0.513$, yet its full-data AP improvements remain comparatively modest. Conversely, African Wildlife achieves larger performance gains despite lower Mixing ($0.075$) and Coverage ($0.260$) values. The comparison between these datasets shows that greater local overlap in CLIP feature space does not necessarily correspond to larger improvements in detection performance, but the absence of overlap can produce a negative impact.

An additional contrast emerges when considering the amount of available real training data. Despite the pronounced distribution gap observed for KITTI, synthetic augmentation improves YOLO26-n by $+6.5$ percentage points in AP under the low-data regime (Table~\ref{tab:lowdata}), whereas the same detector experiences a substantial degradation when the complete real training set is used. The medium and extra-large variants also exhibit small positive gains in the full-data setting. These results demonstrate that similar real--synthetic distribution characteristics can be associated with different augmentation outcomes depending on the training configuration.

Overall, the distribution analysis reveals distinct patterns of real--synthetic compatibility across the evaluated datasets, alongside differences in downstream augmentation performance. The broader implications of these observations for the effectiveness and limitations of synthetic augmentation are discussed in Sec.~\ref{sec:discussion}.

\section{Discussion}
\label{sec:discussion}

\subsection{When Does Synthetic Augmentation Help?}

The experiments show that synthetic augmentation is most beneficial when generated samples add useful variation to an otherwise limited training distribution. This effect is particularly strong in the low-data regime, where every evaluated configuration improves and large gains are observed across VOC 2012, the MSCOCO subset, African Wildlife, Home Objects 3K, and Vessels \& Boats. In contrast, the full-data KITTI experiment shows that synthetic data can be neutral, or detrimental for the smallest detector, when the target domain is highly constrained and the generated distribution does not reproduce those constraints sufficiently well. Taken together with the distribution analysis, these results suggest that synthetic-data utility depends jointly on target-domain compatibility, the complementary variation introduced by generated samples, and the amount of real supervision already available. Real-to-synthetic similarity alone should therefore not be interpreted as a sufficient predictor of downstream improvement.

\subsection{Practical Implications and Limitations}

The results obtained in the low-data regime highlight the practical value of synthetic augmentation when real annotations are scarce. In particular, the relative contribution of synthetic data becomes more pronounced as the amount of available real training data decreases, suggesting that the proposed framework can partially alleviate the limitations imposed by costly or limited data collection and annotation. On Vessels \& Boats and African Wildlife, a third to a half of the real images combined with synthetic data are enough to reach the AP of the complete real training sets.

While these improvements are more substantial than in the full-data regime, the experiments presented here support synthetic data primarily as a complement to real-world annotations rather than as a replacement for them. In 31 of the 32 evaluated settings, the strongest results are obtained by augmenting real training sets with synthetic images. As illustrated in Figure~\ref{fig:low_data_scaling}, synthetic augmentation can substantially narrow the performance gap under limited real-data availability, while the best overall performance is achieved when synthetic data are combined with the complete real training set.

The framework is subject to several limitations. First, reliance on pre-trained generative priors can introduce distribution biases when the target domain deviates substantially from the generator's prior, for example in fixed-viewpoint settings with highly constrained scene structure, as observed for KITTI. Second, the deliberately simple one-category-per-image strategy limits scene-level complexity: generated images do not explicitly model the full range of inter-class interactions, occlusion patterns, and dense multi-object configurations that may be important for high-capacity detectors. Third, the quality of the generated annotations depends on the grounding model used for pseudo-labeling. Although the one-category-per-image strategy reduces semantic ambiguity, missed detections or localization errors may still introduce label noise into the synthetic training set. Finally, the use of different FLUX configurations across datasets should be considered when interpreting cross-domain comparisons, because part of the observed variation may reflect both domain properties and generator configuration. These limitations do not invalidate the downstream results, but they constrain how strongly the distribution analysis can be interpreted causally.

\section{Conclusions}
\label{sec:conclusion}

In this paper, we have presented a simple yet effective training-free pipeline for synthetic data generation in object detection. By leveraging frozen foundation models and a structured \emph{one-category-per-image} strategy, we have demonstrated that it is possible to provide pseudo-labeled synthetic instances that improve detector performance in 31 of the 32 evaluated settings without the overhead of complex manual curation or dataset fine-tuning.

Across the evaluated benchmarks, the results show that synthetic augmentation can provide substantial improvements with both lightweight and larger detectors, with the largest benefits appearing when real training data are scarce. On the industrial Vessels \& Boats dataset, one third of the real images combined with synthetic data matches the AP obtained with the complete real training set. The experiments also show that the effect is domain dependent: generated data can become less useful when the synthetic distribution fails to capture strongly constrained target-domain structure. The contribution of this study is therefore not only the training-free generation workflow, but also its broad empirical characterization across data regimes, detector capacities, and visual domains.

Future research will focus on two main directions. First, we plan to investigate adaptive prompt-generation strategies that use information about real--synthetic distribution differences to guide synthetic data generation, particularly in highly constrained domains where the current pipeline shows reduced effectiveness. Second, we aim to study synthetic data generation as a targeted mechanism for addressing long-tail distributions and class imbalance, generating additional samples for underrepresented or difficult categories and evaluating whether this targeted augmentation can improve detector performance in specialized real-world applications.

\section*{Acknowledgments}

This work was carried out within the project ``A la ULPGC para análisis
matemático de imágenes por CTIM'', funded by the Cabildo de Gran Canaria
(Resolution 45/2021), with the support of Qualitas Artificial
Intelligence and Science (QAISC). The Vessels \& Boats dataset was provided by QAISC within research contract C2024/54 between QAISC and the University of Las Palmas de Gran Canaria. We thank Dr.~Javier Sánchez-Medina (ULPGC) for providing the computing infrastructure used in this work, funded by project EQC2019-006221-P.

\section*{Data and Code Availability}

The code for prompt construction, image synthesis, pseudo-labeling and detector training is available at \url{https://github.com/josericardopenase/training-free-synthetic-data-object-detection}. The synthetic images and annotations generated for the public benchmarks, together with the trained detector weights, are available at \url{https://doi.org/10.5281/zenodo.24397025}. The public benchmarks are available from the sources cited in the manuscript. The Vessels \& Boats dataset and the synthetic images generated for it are owned by QAISC and are not publicly available because of contractual and commercial restrictions. Access may be requested from the corresponding author, subject to permission from QAISC.

\section*{Declaration of generative AI and AI-assisted technologies in the manuscript preparation process}

During the preparation of this work the authors used ChatGPT (OpenAI) and
Claude (Anthropic) in order to edit the language and structure of the
manuscript. After using these tools, the authors reviewed and edited the
content as needed and take full responsibility for the content of the
published article. The synthetic images shown in Figs.~\ref{fig:pipeline-images} and~\ref{fig:domain-specific} were generated with FLUX as part of the method described in
Section~\ref{sec:method}.

\printcredits

\bibliographystyle{elsarticle-num}
\bibliography{refs}

\end{document}